\documentclass[sigconf]{acmart}
\AtBeginDocument{%
  }
\usepackage{tabularx}
\usepackage{colortbl}
\usepackage[export]{adjustbox}
\usepackage{subcaption}
\usepackage{siunitx}
\usepackage{cleveref}   

\newlength{\setuph}

\copyrightyear{2027}
\acmYear{2027}
\setcopyright{cc}
\setcctype{by}
\acmConference[HRI '27]{Proceedings of the 2027 ACM/IEEE International Conference on Human-Robot Interaction}{March 08--12, 2027}{Santa Clara, CA, USA}
\acmBooktitle{Proceedings of the 2027 ACM/IEEE International Conference on Human-Robot Interaction (HRI '27), March 08--12, 2027, Santa Clara, CA, USA}
\acmDOI{10.1145/3833868.3874470}
\acmISBN{979-8-4007-2893-8/2027/03}

\begin{document}

\title{What Makes Robot Motion Hesitant? Producing and Perceiving Hesitancy in Robotic Manipulators}

\author{Srikrishna Bangalore Raghu}
\affiliation{%
 \institution{University of Colorado Boulder}
 \city{Boulder}
 \state{Colorado}
 \country{United States}
}\email{srikrishna.bangaloreraghu@colorado.edu}

\author{Anna Soukhovei}
\affiliation{%
 \institution{University of Colorado Boulder}
 \city{Boulder}
 \state{Colorado}
 \country{United States}
}\email{anna.soukhovei@colorado.edu}

\author{Divya Sai Sindhuja Vankineni}
\affiliation{%
 \institution{University of Colorado Boulder}
 \city{Boulder}
 \state{Colorado}
 \country{United States}
}\email{divyavankineni.vankineni@colorado.edu}

\author{Alessandro Roncone}
\affiliation{%
 \institution{University of Colorado Boulder}
 \city{Boulder}
 \state{Colorado}
 \country{United States}
}\email{alessandro.roncone@colorado.edu}

\begin{abstract}
In human–robot collaboration scenarios, \textsl{how} a robot moves can be as informative as \textsl{what} it is doing. When a robot is unsure whether it can succeed at its task, its motion can be shaped to convey hesitancy. Prior work has asked \textsl{which individual quantities of a fixed robot motion or template shift perceived hesitancy}. This paper asks \textsl{which quantities change, and how, when motion is primarily produced to express a commanded level of hesitancy}. In a kinesthetic teaching study, eleven trained dancers taught a manipulator 66 free-form targeted trajectories at three hesitancy levels (i.e., slight, significant, and extreme). Analyzing the data via end-effector descriptors spanning geometry, timing, smoothness, and amplitude, we see that a higher level is produced as a longer and more circuitous reach with more retreats, while peak speed and acceleration show no detectable change. Learned decoders identify the commanded level for unseen dancers ($\kappa = 0.76$), but they do not exceed a rule based on the duration of the motion alone. In an in-person study, 33 unprimed observers attributed hesitancy to these motions and almost never to the direct, non-hesitant motion at its original speed. However, a slowed direct motion drew similar attributions, and only the extreme level exceeded it. Once primed, the observers decoded the level above chance, although less accurately than the duration rule, and they rated hesitant motion higher than direct motion slowed to the same duration. These results suggest a design hypothesis for generating hesitant motion, in which elapsed time sets the level and a circuitous, retreating path is a candidate cue that separates hesitancy from mere slowness.
\end{abstract}



\begin{teaserfigure}
  \centering
   \includegraphics[width=\linewidth, alt={Overview of the work in four blocks. First, the kinesthetic teaching study, with photographs of the robot arm overlaid with one direct trajectory and with slight, significant, and extreme hesitant trajectories, 22 of each. Second, the end-effector analysis with four descriptor families: geometry, timing, smoothness, and amplitude. Third, machine decoding, in which an LSTM and a Transformer feed a shared readout for classification and regression of the level. Fourth, the in-person perception study with 33 participants, who answer what the robot is expressing in Phase 1 and how hesitant it is in Phase 2.}]{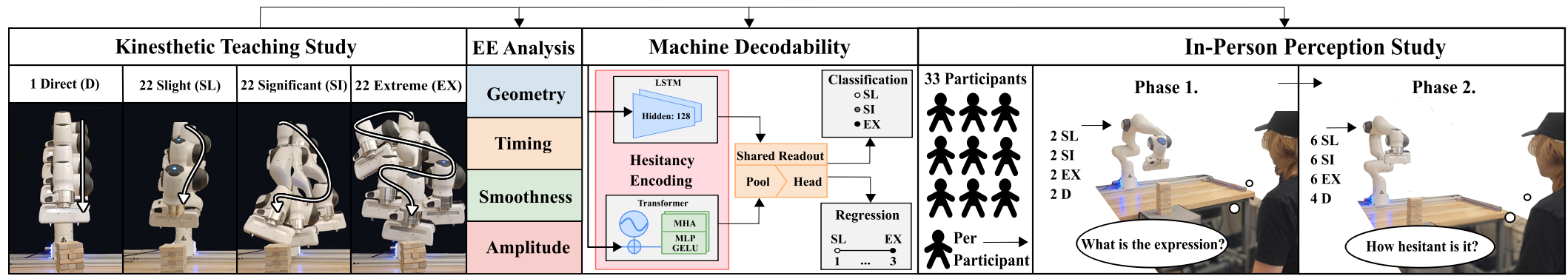}
  \Description{Overview of the work in four blocks. First, the kinesthetic teaching study, with photographs of the robot arm overlaid with one direct trajectory and with slight, significant, and extreme hesitant trajectories, 22 of each. Second, the end-effector analysis with four descriptor families: geometry, timing, smoothness, and amplitude. Third, machine decoding, in which an LSTM and a Transformer feed a shared readout for classification and regression of the level. Fourth, the in-person perception study with 33 participants. In Phase 1, each participant watches two slight, two significant, two extreme, and two direct trajectories and answers what the robot is expressing. In Phase 2, each participant watches six trajectories per level and four direct ones and answers how hesitant the robot is.}
  \caption{Eleven dancers kinesthetically teach 66 hesitant
trajectories at three levels. We analyze the recordings with end-effector descriptors and LSTM/Transformer decoding, while evaluating them in a two-phase perception study with 33 observers.}
  \label{fig:pipeline}
\end{teaserfigure}
\maketitle
\section{Introduction}
\label{sec:introduction}
As robots become widespread in our everyday lives, reliable and effective human–robot collaboration shifts from being a convenience to a necessity. In locations spanning from industrial warehouses to homes, it is imperative that humans feel comfortable and safe around robots, while efficiently achieving a shared goal. Cohesive collaboration requires the robot to clearly communicate what it intends to do and how confident it is in doing it, so that humans can form an accurate mental model of it (i.e., an understanding of its capabilities, goals, and limitations) \cite{mental_model, lohrmann2024conventions, roncone2017transparent}. Verbal communication is the most familiar channel for this, but humans rely on nonverbal cues even when speech is available \cite{human_nonverbal}, and equipping robots with such cues strengthens team coherence and cooperation \cite{robot_nonverbal, dragan2013legibility}. In robotics, a widely applicable nonverbal cue is motion, which can convey readable signals about a robot's intentions and confidence \cite{tung2024workspace, lohrmann2024predictability}. Expressive robot motion has been studied extensively, enabling robots to convey emotions such as happiness, sadness, and anger through movement alone \cite{DMP,dorsa_quadruped,quadruped_roman, emotion_icra, icsr_emotion, apple_emotion}. However, far less attention has been paid to task-relevant expressions, where the robot communicates information about its functionality with respect to the task. 

\textsl{Functional expressivity} is defined as the robot’s ability to communicate its functional capabilities and limitations \cite{laban_shape_roman}. Among functional states, the expression of \textsl{uncertainty} is well understood in humans. When a person is unsure whether an action will succeed, the uncertainty is visible in the action itself, where the motion slows down and the frequency of pauses and retreats increases \cite{moon2011did, human_hesitation_1}. This behavioral
expression of uncertainty is called \textsl{hesitancy}. Robots have no such native expression, since their uncertainty is contained in a planner's confidence estimate that the people around them cannot see. This provides us an opportunity to extend the human channel to robots by shaping their motion to convey hesitancy, which is particularly consequential in human-robot collaboration. Whether a robot expresses hesitancy shapes how people coordinate, where they allocate attention, and when they intervene \cite{admoni2014deliberate, moon2021design, schombs2024robot, brawer2023transparent}, and conveying uncertainty through motion can help nearby humans calibrate trust, anticipate failure, and step in when needed \cite{bhatt2021uncertainty,kwon2018expressing, brule2016warning, ries2025gaze, hulle2024eyes}. Like any other expression, hesitancy is not binary. An agent's level of hesitancy spans a continuous spectrum, where the agent could be slightly unsure, be significantly doubtful, or contemplate avoiding the task completely \cite{binarynot,binarynot1}. Humans routinely identify the individual levels of hesitancy from each other's movement \cite{human_nonverbal, human_hesitation_1, human_hesitation_2}.

For robot motion, prior work has investigated \textsl{which quantities of a fixed motion or template shift perceived hesitancy}. It has not asked \textsl{which quantities change, and how, when motion is produced to express a commanded level of hesitancy}. This paper answers that question. We present an in-depth analysis of free-form manipulator motion kinesthetically taught by 11 trained dancers, each instructed to express three commanded levels of hesitancy (slight, significant, and extreme). Dancers' movement expertise provides controlled, repeatable demonstrations while allowing free-form expression \cite{free_form, free_form_1}, giving each trajectory a production-side ground-truth hesitancy level \cite{ground_truth}. We then examine which quantities encode the commanded level, how they scale, whether unprimed observers spontaneously attribute hesitancy, and whether human and machine observers can decode the level without pairwise comparison.

In summary, this paper contributes (i) two complementary user studies on the production and perception of 66 free-form hesitant trajectories, kinesthetically taught to a Franka Emika Panda manipulator by 11 trained dancers, and (ii) an in-depth analysis of this dataset through end-effector characterization and Transformer and LSTM decoding.

Thus, this work treats the level of hesitancy as a measured signal rather than as a designed effect, and it provides an empirical starting point for robots to express their uncertainty through motion. The project website can be found here: \url{https://brsrikrishna.github.io/HRI2027}.

\section{Related Work}
\label{sec:related_work}

Robots have expressed hesitancy through multiple modalities, including speech \cite{hesitant_speech_1, hesitant_speech_2, hesitant_speech_3}, touch \cite{hesitant_touch_1, hesitant_touch_2, hesitant_touch_3}, and, most relevant to this work, motion \cite{survey_1, moon2021design, laban_shape_roman}. Within motion, one line of work treats hesitancy as a binary expression (i.e., a single hesitant behavior that is present or absent), realized as a hand-designed velocity profile for mobile robots \cite{sensors}, a kinesthetically taught movement quality on a manipulator \cite{laban_shape_roman}, or a style cost learned from human preferences and imposed through trajectory optimization \cite{zhou2018cost}. A second line pursues the level itself by varying quantities of a fixed robot motion or template to shift perceived hesitancy or conveyed uncertainty \cite{moon2013design, moon2021design, zhou2017expressive, hough2017s, schombs2024robot, bector2026anatomy}.
\settoheight{\setuph}{\includegraphics{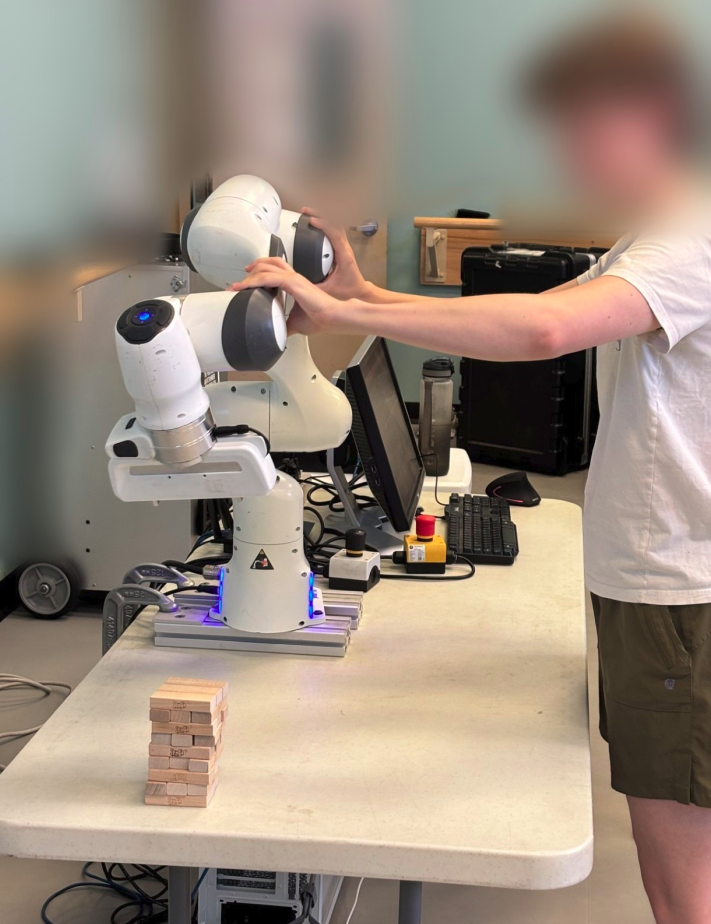}}

\begin{figure*}[t]
  \centering
  \begin{subfigure}[b]{0.2\textwidth}
    \centering
    \includegraphics[width=\linewidth, trim={0 {0.12\setuph} 0 0}, clip, alt={Photograph of a dancer holding the robot arm and guiding its gripper toward a Jenga tower on a table.}]{figures/first_page.png}
    \caption{}
    \label{fig:teaser-setup}
  \end{subfigure}%
  \hfill
  \begin{subfigure}[b]{0.745\textwidth}
    \centering
    \includegraphics[width=\linewidth, alt={Three 3D plots of end-effector trajectories, one for each hesitancy level, with 22 trajectories per plot colored by dancer and the class mean drawn as a dashed line. The trajectories form a narrow bundle at the slight level, spread out at the significant level, and form a dense tangle at the extreme level.}]{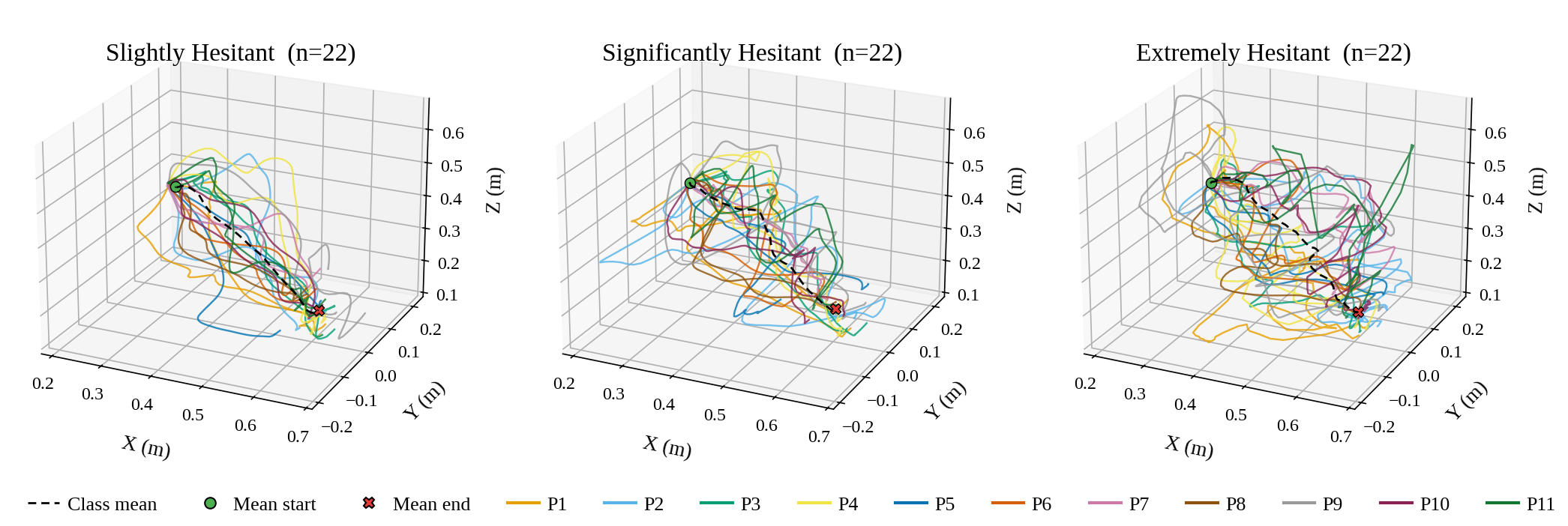}
    \caption{}
    \label{fig:teaser-trajs}
  \end{subfigure}
  \Description{Panel a is a photograph of a dancer holding the robot arm and guiding its gripper toward a Jenga tower on a table. Panel b shows three 3D plots of end-effector trajectories, one for each hesitancy level, with 22 trajectories per plot colored by dancer and the class mean drawn as a dashed line. The trajectories form a narrow bundle at the slight level, spread out at the significant level, and form a dense tangle at the extreme level.}
  \caption{(a) A dancer performing kinesthetic teaching on the Franka Emika Panda manipulator to generate hesitant trajectories towards the Jenga tower at three commanded intensity levels (i.e., slight, significant, and extreme). (b) End-effector trajectories per hesitancy level
    ($n{=}22$ each, dashed: class mean).}
  \label{fig:teaser}
\end{figure*}
This second line of work originates with Moon et al. \cite{moon2011did}, who recorded hesitant human wrist trajectories and replayed them on a robotic manipulator. Here, the observers recognized the hesitation from the end-effector alone. Furthermore, kinematic analysis of these trajectories produced the Acceleration-based Hesitation Profile (AHP), a template that captured the launch, halt, and retract structure of hesitant motion \cite{moon2013design}. However, scaling the template's launch acceleration across three amplitudes did not change perceived hesitancy. Based on human dyad motion capture \cite{moon2021design}, the subsequent Negotiative Hesitation Generator (NHG) used kickback distance and re-attempt count to control hesitancy. Likewise, sweeping these parameters failed to yield a monotone intensity scale. In both templates, human hesitation serves as a design input rather than the level-carrying signal itself. Within the same body of work, a robot's expression of its confidence was controlled through elapsed time. Zhou et al. \cite{zhou2017expressive} padded a fixed geometric path with pauses and speed changes to alter how confident a manipulator appeared. Hough and Schlangen coupled a robot's speed and pre-action wait times directly to its internal confidence estimate, where the observers' confidence ratings closely followed that estimate \cite{hough2017s}. Sch\"ombs et al. adapted this mapping to an in-person collaborative packing task \cite{schombs2024robot}. 

These studies have two limitations. First, the rated expression is \textsl{confidence}, named by the researchers themselves rather than allowing the observers to attribute it spontaneously. In the latter two studies, the robot's expression was disclosed beforehand \cite{hough2017s, schombs2024robot}. Second, the temporal channel is not decomposed. Speed is either yoked to waiting time \cite{hough2017s} or deployed only in combination after proving to be the weakest cue in isolation \cite{schombs2024robot}, which leaves open whether the percept depends on speed or on elapsed time. 
Closest to our work, Bector et al. organized uncertainty-related states in a Commitment-Vigilance space derived from Laban Effort \cite{bector2026anatomy}, where observers reliably identified which of four states a trajectory expressed. The descriptor values, however, are hand-set inputs, and the four base trajectories are authored by animators to exhibit them, one per state. Furthermore, the intensity of hesitation is assessed pairwise, and reduced approach acceleration reads as both hesitant and fearful. In this paper, we reverse this direction, since our descriptors are outputs that we measure from dancer-taught motion primarily produced to express a commanded level of hesitancy.

\section{Methods}
\label{sec:methods}
We first perform a kinesthetic teaching study to collect a dataset of motions produced at commanded hesitancy levels (\Cref{sec:dataset}). Then, we answer three research questions.

\textbf{RQ1} (\Cref{sec:ee-analysis}): \textsl{For a robotic manipulator, which end-effector quantities change when motion is produced at a commanded
hesitancy level, and how do they scale across levels?} Prior work
characterized human hesitation structurally, as launches, halts, and
retractions \cite{moon2011did, moon2013design}. Therefore, we predict that a
commanded increase in hesitancy deepens this structural disruption of the
reach, rendering it longer, less direct, and less fluent.
\textbf{H1}: Descriptors corresponding to path geometry, timing, and smoothness track the commanded hesitancy level. We make no prediction for the quantities that prior templates scaled without perceptual effect \cite{moon2013design, moon2021design}, and we leave it to the data whether they change with the level or not.

\textbf{RQ2} (\Cref{sec:decoding}): \textsl{Is the commanded level of hesitancy recoverable from the recorded motion alone?} A descriptor can separate the levels on average while individual trajectories remain ambiguous. Whether a single trajectory is sufficient to identify its level, from end-effector or joint-space signals, is a separate question. We test two hypotheses. \textbf{H2a}: Learned decoders recover the commanded level above chance for performers unseen during training. \textbf{H2b}: End-effector representations are at least as decodable as their joint-space counterparts.

\textbf{RQ3} (\Cref{sec:user-study}): \textsl{Do unprimed human
observers perceive the commanded hesitancy?} In prior studies, observers were either told beforehand what the motion encoded or compared intensities side by side \cite{hough2017s, schombs2024robot, bector2026anatomy}. Moreover, a
decoder can exploit regularities that no observer perceives. Thus, machine decodability does not imply human legibility. With these considerations, we test two hypotheses. \textbf{H3a}: Observers attribute hesitancy spontaneously to the hesitant trajectories rather than to purely time-stretched direct trajectories. \textbf{H3b}: Observers decode the commanded level above chance, beyond the performance of a duration-only classifier.

Throughout our work, the end-effector is the unit of analysis, since the dancers
shaped it without any embodiment awareness of the joint space. H2b tests this choice from the decoding side.

\subsection{Kinesthetic teaching study}
\label{sec:dataset}
We recruited 11 dancers (2 men, 9 women, 9 dancers with 10 or more years of dance training, and 2 dancers with 1--10 years of dance training). The specific genres of the dancers’ expertise spanned Hip-Hop, Ballet, Contemporary, and Jazz. As seen in \Cref{fig:teaser-setup}, we used the Franka Emika Panda robotic manipulator in an IRB-approved kinesthetic teaching setting (gravity-compensation / compliant guidance), where the dancers physically guided the robot from its default configuration towards the Jenga tower. The recruitment was done through emails, where the compensation was \$15 an hour. To isolate expressive differences while keeping the goal constant, the robot always initiated its motion from the same start configuration while the Jenga tower's pose remained fixed in the workspace. Each dancer performed two takes at each of three commanded levels, \textsl{slight}, \textsl{significant} and \textsl{extreme}, always in this order, resulting in $11 \times 3
\times 2 = 66$ trajectories (\Cref{fig:pipeline}) \cite{raghu2026dancehesitate}. For each hesitancy level, the instruction we provided was a single sentence naming the level (``guide the robot to the Jenga tower as if it were expressing [slight / significant / extreme] hesitancy''), with no description of how hesitant motion should
look. The two takes were two attempts at the same instruction rather than rehearsed repetitions, and we treat them as replicates of one commanded level, which is why the
dancer-level analysis averages them (\Cref{sec:ee-analysis}). Before instructing the dancers to guide the robot, we showed them a single direct, non-hesitant reference trajectory, kinesthetically guided by the experimenter. Therefore, the resulting kinematics are a product of the expressive act rather than a parameterization that we imposed. We recorded the \texttt{franka\_states} ROS topic at \SI{30}{\hertz}, and primarily focused on joint positions $q$, velocities $\dot{q}$, torques $\tau$ and the end-effector pose ${}^{O}T_{EE}$. Cartesian quantities are evaluated at the end-effector frame (i.e., \texttt{panda\_grasptarget}), so that the position- and velocity-derived descriptors refer to the same physical
point. The end-effector's linear velocity $\mathbf{v_{EE}} = (J(q)\,\dot{q})_{1:3}$ is obtained from the robot's joint velocities through the Jacobian $J$ expressed in world axes. The acceleration and jerk values of the end-effector are obtained by successive numerical differentiation of $\mathbf{v_{EE}}$ using second-order central differences. 

\subsection{End-effector cue characterization}
\label{sec:ee-analysis}

After obtaining the dataset, we characterize each trajectory with twelve end-effector descriptors organized into four families: path geometry, timing, smoothness, and amplitude (\Cref{tab:cues}). Each trajectory consists of $N$ end-effector position samples $\mathbf{p}_t \in \mathbb{R}^3$, $t=1,\dots,N$, with $\Delta t$ taken from the recorded timestamps, and total duration $T=(N{-}1)\,\Delta t$. The goal position is $\mathbf{g}=\mathbf{p}_N$, and $\ell_t=\lVert\mathbf{p}_{t+1}-\mathbf{p}_t\rVert$ denotes the length of step $t$. Speed is $v_t=\lVert \mathbf{v}_{EE}(t)\rVert$, where $\mathbf{v}_{EE}$, $\mathbf{a}_t$, and $\mathbf{j}_t$ are the end-effector velocity, acceleration, and jerk, while $A=\max_t v_t$ is the peak speed. $\mathcal{A}\subset\{1,\dots,N{-}1\}$ is the set of steps that move away from the goal by more than $\epsilon=\SI{1e-6}{\metre}$, that is, steps with $\lVert\mathbf{p}_{t+1}-\mathbf{g}\rVert > \lVert\mathbf{p}_{t}-\mathbf{g}\rVert + \epsilon$. For spectral descriptors, $V_k$ is the one-sided discrete Fourier transform of the speed profile, with bin index $k$ and frequency resolution $\Delta f$. $\hat{P}_k=\lvert V_k\rvert / \max_k \lvert V_k\rvert$ is the magnitude spectrum normalized by its maximum, and $f_c$ is the adaptive cutoff frequency, taken as the frequency of the last bin with $\hat{P}_k\ge 0.05$ within $f\le\SI{10}{\hertz}$.

\definecolor{cGeom}{HTML}{D6E4F0}
\definecolor{cTime}{HTML}{FBE3CD}
\definecolor{cSmooth}{HTML}{D9EAD8}
\definecolor{cAmp}{HTML}{F8CECC}

\DeclareRobustCommand{\cbox}[1]{\colorbox{#1}{\rule{0pt}{5.5pt}\rule{5.5pt}{0pt}}}

\begin{table}[t]
\footnotesize
\caption{End-effector descriptors, grouped by family from top to bottom: \cbox{cGeom}~geometry (three rows), \cbox{cTime}~timing (one row), \cbox{cSmooth}~smoothness (four rows), \cbox{cAmp}~amplitude (four rows).}
\label{tab:cues}
\setlength{\tabcolsep}{4pt}

\renewcommand{\arraystretch}{1.0}
\begin{tabularx}{\columnwidth}{@{}l>{\centering\arraybackslash}X@{}}
\toprule
\textbf{Descriptor} & \textbf{Definition} \\
\midrule
\rowcolor{cGeom} Directness ratio & $\lVert\mathbf{p}_N-\mathbf{p}_1\rVert \big/ \sum_{t}\ell_t$ \\
\rowcolor{cGeom} Backtracking fraction & $\sum_{t\in\mathcal{A}}\ell_t \big/ \sum_{t}\ell_t$ \\
\rowcolor{cGeom} Progress reversals & $\lvert\{t\in\mathcal{A} : t-1\notin\mathcal{A}\}\rvert$ \\
\rowcolor{cTime} Duration & $T=(N-1)\,\Delta t$ \\
\rowcolor{cSmooth} Log dimensionless jerk~\cite{hogan2009sensitivity} & $\ln\!\big(\tfrac{T^{3}}{A^{2}}\int_{0}^{T}\lVert\mathbf{j}(t)\rVert^{2}\,\mathrm{d}t\big)$ \\
\rowcolor{cSmooth} Spectral arc length~\cite{balasubramanian2015analysis} & $-\sum_{k}\sqrt{(\Delta f/f_c)^{2}+\delta_k^{2}}$\textsubscript{a} \\
\rowcolor{cSmooth} Acceleration peaks & $N_{\mathrm{pk}}=\lvert\operatorname{peaks}(\lVert\mathbf{a}_t\rVert)\rvert$\textsubscript{b} \\
\rowcolor{cSmooth} Acceleration peaks/s & $N_{\mathrm{pk}}/T$ \\
\rowcolor{cAmp} Mean speed & $\tfrac{1}{N}\sum_{t} v_t$ \\
\rowcolor{cAmp} Peak speed & $\max_t v_t$ \\
\rowcolor{cAmp} Mean acceleration & $\tfrac{1}{N}\sum_{t}\lVert\mathbf{a}_t\rVert$ \\
\rowcolor{cAmp} Peak acceleration & $\max_t\lVert\mathbf{a}_t\rVert$ \\
\bottomrule
\end{tabularx}\par\vspace{2pt}
{\offinterlineskip\raggedright
\strut{\scriptsize \textsubscript{a}\,$\delta_k=\hat{P}_{k+1}-\hat{P}_k$, over $f\le\SI{10}{\hertz}$ to the last bin with $\hat{P}_k\ge0.05$.}\par
\strut{\scriptsize \textsubscript{b}\,Peak prominence $\ge5\%$ of range, min.\ separation 6 samples, min.\ width 2.}\par}
\end{table}

We estimate smoothness in two ways. The first is log dimensionless jerk, which grows with every halt, restart, and change of direction. Its $T^3/A^2$ normalization cancels a uniform rescaling in size or time~\cite{hogan2009sensitivity}, but not the number of sub-movements. The second is spectral arc length, which lengthens as intermittent corrections add
high-frequency content to the speed profile~\cite{balasubramanian2015analysis}. Since the acceleration-peak count relies on the norm of the acceleration, a change of direction registers even when the arm does not slow down. The amplitude descriptors are the quantities earlier
template-based work varied directly~\cite{moon2013design, schombs2024robot}. We retain them to test whether they change with the hesitancy level when motion is produced freely. 
Because duration itself rises with hesitancy and mechanically inflates
cumulative descriptors, we report every descriptor both raw and with
duration partialed out, where the residual from a linear fit on duration is
re-tested, and a partial Spearman correlation holds duration constant.
Acceleration peaks per second removes duration dependency by construction and
asks whether hesitant motion is denser in corrections rather than merely
longer.

We treat the dancer, rather than the trajectory, as the unit of analysis, since a dancer's
two takes per level are not independent. Thus, we average each dancer's takes within each hesitancy level, resulting in 11 values per level. With too few values to verify distributional
assumptions, we use rank-based repeated-measures tests, where each comparison is made within a dancer. We use a Friedman omnibus across the three levels, a
Wilcoxon signed-rank test of extreme against slight, and a Spearman trend
across the ordered levels, with Cohen's $d$ (population SD
across dancers) for the slight-to-extreme contrast and a percentile 95\% interval from 4000 bootstrap resamples of dancers. 
Benjamini--Hochberg correction is applied within each analysis
across every descriptor computed in it (nineteen dynamic descriptors, of which \Cref{tab:cues} lists nine, eighteen in the residualized analysis, three path-geometry descriptors). Finally, because a few expressive dancers could
drive a population effect, every descriptor is also tested one dancer at a
time with an exact sign test on the number of dancers moving in the
predicted direction. Here, peak speed, peak acceleration, and mean acceleration, which show no detectable population-level effect, serve as comparison descriptors with a decrease assumed as their predicted direction.
\subsection{Machine decodability}
\label{sec:decoding}

Next, we ask whether a learned decoder can recover the commanded hesitancy level, especially from the end-effector alone. We train a two-layer
LSTM (hidden $128$, dropout $0.3$) and a two-layer Transformer encoder
($d_{\text{model}} = 128$, $8$ heads), both with mean temporal pooling across $22$ feature
sets (\Cref{fig:pipeline}). A direct comparison would disadvantage the end-effector, since the recordings contain three joint modalities but only the static end-effector pose. Therefore, we derive the end-effector twist and a torque-projected wrench through the arm Jacobian, with linear acceleration and jerk as finite differences of the linear velocity, giving a like-for-like partner to each joint modality. Our argument rests on two comparisons, namely the single-modality velocity channels (end-effector linear and angular velocity against joint velocity) and the \num{30}-dimensional end-effector-only set against the \num{21}-dimensional joint set. Trajectories are subsampled by two ($\approx
\SI{15}{\hertz}$) to bound the Transformer's quadratic cost, which is acceptable because hesitancy is a low-frequency phenomenon. Sequences keep their recorded length, so that mean-pooled positional encodings can expose duration to the Transformer for any feature set. Since a dancer's two takes are near-duplicates, we partition by
dancer, so that every test trajectory comes from a performer the model has never seen, and a further subset of \textsl{training} dancers is held out for early stopping within each fold. This ensures that the reported test set never participates in model
selection. We use $5$ folds and $5$ seeds and report mean and
standard deviation across seeds. Training uses Adam (learning rate $10^{-3}$,
batch $16$, weight decay $10^{-4}$, gradient clipping $1.0$) for up to $100$
epochs, stopping early after $20$ without validation improvement. Since the level
is ordinal, the primary metric is quadratic-weighted $\kappa$ (chance $0$), with
accuracy (chance $1/3$). The same ablations are also run as an ordinal regression, checking that the ordering is not an artifact of treating an ordered variable as nominal. Per-dancer decodability re-aggregates the same out-of-fold predictions.
\subsection{Perception study}
\label{sec:user-study}
\begin{figure*}[t]
  \centering
  \includegraphics[width=0.8\linewidth, alt={Three violin plots with box plots, one for each path-geometry descriptor, across the slight, significant, and extreme levels. The median directness ratio falls from 0.68 to 0.49 to 0.30. The median backtracking fraction rises from 0.09 to 0.12 to 0.28. The median number of progress reversals rises from 7.5 to 10 to 14.}]{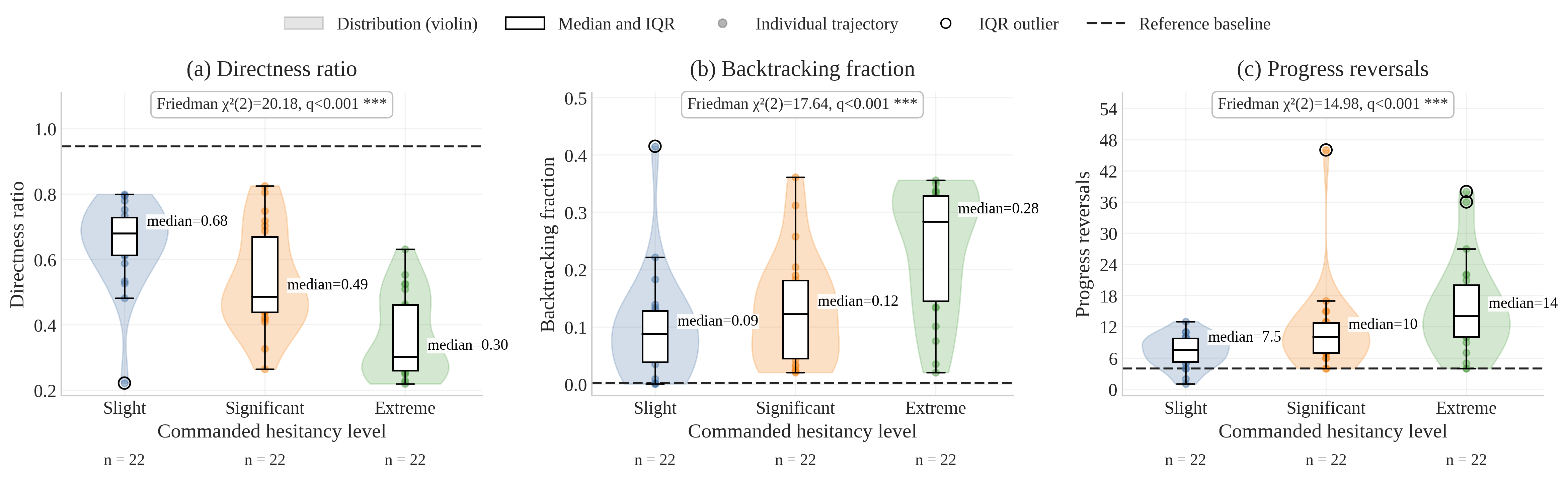}
  \Description{Three violin plots with box plots, one for each path-geometry descriptor, across the slight, significant, and extreme levels. The median directness ratio falls from 0.68 to 0.49 to 0.30. The median backtracking fraction rises from 0.09 to 0.12 to 0.28. The median number of progress reversals rises from 7.5 to 10 to 14. A dashed line in each plot marks the non-hesitant reference trajectory.}
  \caption{Path-geometry distributions per commanded level. (a)~directness
  ratio, (b)~backtracking fraction, (c)~progress reversals. Violins show the
  trajectory-level distribution, while boxes provide the median and the IQR. The dashed line corresponds to
  the non-hesitant reference trajectory. Annotations report the dancer-level Friedman omnibus (FDR-corrected).}
  \label{fig:pathgeom}
\end{figure*}
To test whether the kinesthetically taught trajectories are perceived as \textsl{hesitant} by human observers, we ran an IRB-approved two-phase study, compensated at \$15 an hour, in which $33$ adults watch the physical robot replay recorded trajectories (\Cref{fig:pipeline}). The participants were recruited through emails and flyers. Hesitant stimuli are drawn in counterbalanced subsets across participants, so that trajectories as well as participants are sampled. The reference trajectory that the dancers saw as their anchor serves as the control, presented at its original duration (\SI{3.2}{\second}, the \textsl{natural} control below) and uniformly time-stretched to approximate the hesitancy class mean durations (7.4, 10.4 and 16.8 s). 
Each phase begins with unscored practice trials, which are excluded from analysis. In the first phase, the participants are not told that the study concerns hesitancy. They see eight trajectories (two per level, two direct controls) under a neutral cover story, and the word \textsl{hesitancy} is never spoken. After observing each trajectory, we ask the participant to describe freely what the robot was expressing, with an explicit ``nothing in particular'' option. Responses are coded against a four-code codebook (i.e., hesitancy-related, other emotion/attitude/intention, malfunction, nothing) whose categories were fixed before data collection and whose decision rules were fixed before coding began. Two authors performed coding independently from condition-stripped response sheets, with Cohen's $\kappa$ for agreement and disagreements resolved by discussion. In the second phase, we tell the participants that the motions convey hesitancy, and we ask them to judge its level. Here, we execute $22$ trajectories (six per level, four direct controls) one at a time and ask the participants to assign a 0--100 hesitancy score plus a categorical level, in randomized class-balanced order. We analyze the first phase with a logistic model fit to the hesitant trials, predicting whether a hesitancy-related attribution occurred from level alone and together with standardized duration. The planned crossed random intercepts for participant and trajectory were estimated at zero. So, we report the logistic fit with 95\% percentile intervals from a joint bootstrap over participants and trajectories (4000 resamples), and per-participant Wilcoxon tests between levels. We analyze the second phase with a linear mixed model on the 0--100 score with crossed random intercepts for participant and trajectory, and a cumulative-link (ordinal logistic) model on the categorical response with intervals from the same bootstrap, both fit to the hesitant trials with level and standardized duration as predictors, alongside per-participant rank correlations and per-level accuracies. An exploratory mixed model pools hesitant and control judgments to compare them at equal duration. Each time-stretched control is compared with its duration-matched hesitant
class by a Wilcoxon signed-rank test on per-participant means. Since duration alone is partly diagnostic, human performance is also
compared against a duration oracle, which is a rule that assigns each trajectory the class whose mean duration is nearest, with class means taken from the stimuli themselves. The three duration-matched contrasts are Holm-corrected
as one family.
\section{Results}
\label{sec:results}
\subsection{Graded structure in the end-effector path}
\label{sec:res-path}
Across the three commanded hesitancy levels, the mean end-effector path traces a
similar course while individual trajectories fan out from a narrow sheaf at
\textsl{slight} to a dense tangle at \textsl{extreme}
(\Cref{fig:teaser-trajs}). Here, increasing hesitancy does not re-route the trajectory. Rather, it lengthens the exploration around the average path. All three path-geometry descriptors track the commanded level monotonically at the
dancer level (\Cref{fig:pathgeom}). The directness ratio falls
(trajectory-level median $0.68 \rightarrow 0.49 \rightarrow 0.30$, Friedman
$\chi^2(2)=20.18$, $q<0.001$, dancer-level Spearman $\rho=-0.70$), the
backtracking fraction rises ($0.09 \rightarrow 0.12 \rightarrow 0.28$,
$\chi^2(2)=17.64$, $q<0.001$, $\rho=+0.54$), and progress reversals multiply
($7.5 \rightarrow 10 \rightarrow 14$; $\chi^2(2)=14.98$, $q<0.001$,
$\rho=+0.53$). The paired slight-versus-extreme contrast is significant for
every descriptor ($p<0.001$) and every dancer shifts in the predicted
direction. With the start and goal fixed, lower directness means a longer path (mean $0.65 \rightarrow 0.86 \rightarrow 1.32$\,m, direct reference $0.41$\,m). Thus, the path itself changes in an ordered manner with the commanded hesitancy level.
\begin{figure*}[t]
  \centering
  \includegraphics[width=0.8\textwidth, alt={Eight line plots of trajectory-level means across the slight, significant, and extreme levels. Log dimensionless jerk, acceleration peaks, duration, and acceleration peaks per second rise with the level. Mean speed falls slightly. Mean acceleration, peak acceleration, and peak speed stay nearly flat.}]{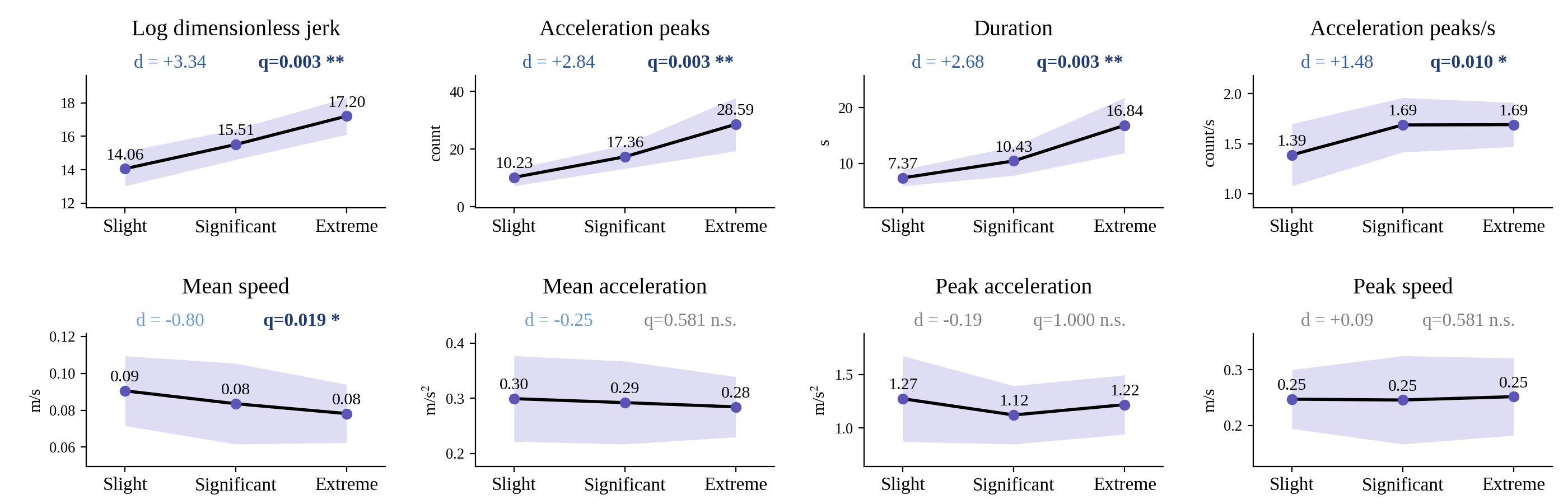}
  \Description{Eight line plots of trajectory-level means with shaded bands of one standard deviation, across the slight, significant, and extreme levels. In the top row, log dimensionless jerk rises from 14.06 to 15.51 to 17.20, acceleration peaks rise from 10.23 to 17.36 to 28.59, duration rises from 7.37 to 10.43 to 16.84 seconds, and acceleration peaks per second rise from 1.39 to 1.69 and stay at 1.69. In the bottom row, mean speed falls slightly from 0.09 to 0.08 meters per second, while mean acceleration, peak acceleration, and peak speed stay nearly flat.}
  \caption{Dynamic descriptors across the three levels, ranked by the
dancer-level slight-to-extreme Cohen's $d$ ($n=11$). Panels display the
trajectory-level mean $\pm 1$\,SD. $d$ and the FDR-corrected Wilcoxon $q$ are dancer-level ($^{*}q<0.05$, $^{**}q<0.01$). Top row: the descriptors that track the level including the duration-free rate form.
Bottom row: mean speed declines, while the amplitude descriptors show no detectable change.}
  \label{fig:dynamics}
\end{figure*}

\subsection{The cue signature: time and travel}
\label{sec:res-cues}
\begin{figure*}[t]
  \centering
  \includegraphics[width=0.8\textwidth, alt={Bar chart of quadratic-weighted kappa for an LSTM and a Transformer on 22 feature sets. The Transformer reaches 0.73, 0.76, and 0.76 on the three velocity channels, 0.72 on the 30-dimensional end-effector set, and 0.68 on the 21-dimensional joint set. The LSTM is lower on every feature set. A dashed line marks the duration-only rule at 0.75.}]{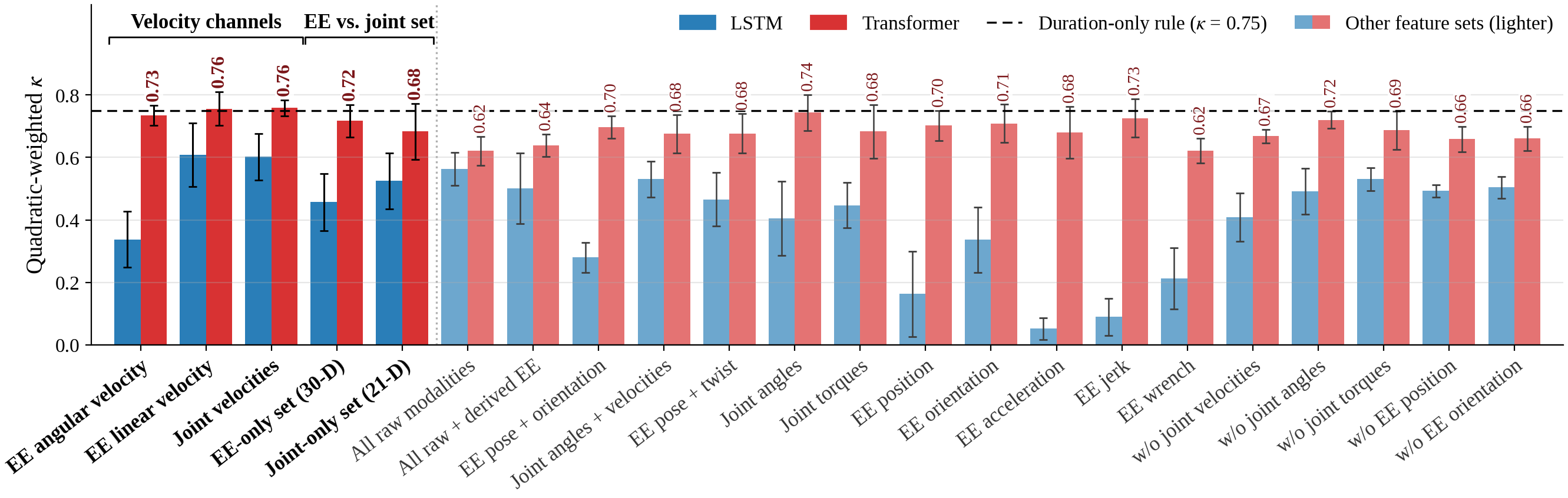}
  \Description{Bar chart of quadratic-weighted kappa for an LSTM and a Transformer on 22 feature sets, with error bars for the standard deviation over seeds. Five feature sets are highlighted in two groups. In the velocity channels group, the Transformer reaches 0.73 for end-effector angular velocity, 0.76 for end-effector linear velocity, and 0.76 for joint velocities. In the end-effector versus joint group, it reaches 0.72 for the 30-dimensional end-effector set and 0.68 for the 21-dimensional joint set. The other 17 feature sets are drawn in lighter colors, with Transformer values between 0.62 and 0.74. The LSTM is lower than the Transformer on every feature set. A dashed horizontal line marks the duration-only rule at 0.75.}
  \caption{Quadratic-weighted $\kappa$ (mean $\pm$ SD over five seeds, Transformer values annotated) across all 22 feature sets under leave-dancers-out cross-validation, chance $\kappa = 0$. Full-strength bars mark the two comparisons that our argument rests on, the dashed line marks the duration-only rule ($\kappa = 0.75$), and pale bars show the remaining feature sets for context. We compare feature sets within each model and do not interpret the differences between the LSTM and the Transformer.}
  \label{fig:decoding}
\end{figure*}
The dynamic descriptors split into a set with large raw effects and a counter-signature set with no detectable effects (\Cref{fig:dynamics}). The large raw effects are smoothness loss (log dimensionless jerk, trajectory-level means $14.06 \rightarrow 15.51
\rightarrow 17.20$, $d=+3.34$, $q=0.003$), micro-correction count
(acceleration peaks, $10.2 \rightarrow 17.4 \rightarrow 28.6$, $d=+2.84$,
$q=0.003$), and duration ($7.4 \rightarrow 10.4 \rightarrow 16.8$\,\si{\second}, $d=+2.68$, $q=0.003$). The jerk- and peak-based smoothness measures agree with each other, and spectral arc length trends the same way without surviving correction ($d=-1.06$, $q=0.067$). Alongside the path-geometry gradients of
\Cref{sec:res-path}, every family named in H1 tracks the level,
\textbf{supporting H1}. The amplitude descriptors are the counter-signature, since peak speed ($d=+0.09$, $q=0.58$), peak acceleration ($d=-0.19$, $q=1.00$) and mean acceleration ($d=-0.25$, $q=0.58$) do not track the level. Since the dancers hand-guided a compliant arm, which partly sets the pace of the motion, this result may reflect the teaching modality. Because duration equals path length divided by mean speed, the added time can be split into added travel and reduced speed. From slight to extreme, the path grows $2.0\times$ and the duration $2.3\times$. On a log scale, about 85\% of the added time is added travel, while mean speed declines modestly ($d=-0.80$). Thus, a more hesitant reach is longer, less smooth, and more wandering, but it is neither faster nor more forceful.
Duration control qualifies this claim (\Cref{tab:duration}). Partialing out duration reduces the jerk and peak-count trends from $+0.83$ and $+0.88$ to $+0.17$ and $+0.48$, and no residualized descriptor survives correction at $n=11$. Log dimensionless jerk is the clearest case. Across the 66 trajectories it grows as $3.75\ln T$ ($R^2=0.90$), close to the $4\ln T$ expected when a reach is extended by further sub-movements. Acceleration peaks per second are elevated ($d=+1.48$ $[+0.93, +2.47]$, $q=0.010$) but plateau after the first step ($1.39 \rightarrow 1.69 \rightarrow 1.69$). Thus, correction density separates slight from the two higher levels, but not those from each other. Therefore, we state the signature as \textsl{a longer and more circuitous reach at much the same speed}. Full residualization is a conservative bound, since it also removes signal legitimately expressed
through time.
\begin{table}[t]
\footnotesize
\caption{Duration control at the dancer level ($n=11$). Spearman trend before ($\rho$) and after ($\rho_{\mid T}$) partialing out duration, and the slight-to-extreme Cohen's $d$ before ($d$) and after ($d_{\mathrm{res}}$) residualizing duration, with the residualized FDR-corrected Wilcoxon $q_{\mathrm{res}}$. No residualized effect survives correction
($q_{\mathrm{res}} > 0.45$).}
\label{tab:duration}
\setlength{\tabcolsep}{3.5pt}
\begin{tabular}{@{}lrrrrr@{}}
\toprule
\textbf{Descriptor} & $\boldsymbol{\rho}$ & $\boldsymbol{\rho_{\mid T}}$ &
$\boldsymbol{d}$ & $\boldsymbol{d_{\mathrm{res}}}$ & $\boldsymbol{q_{\mathrm{res}}}$ \\
\midrule
Log dimensionless jerk   & $+0.83$ & $+0.17$ & $+3.34$ & $+0.77$ & $0.62$ \\
Acceleration peaks       & $+0.88$ & $+0.48$ & $+2.84$ & $+0.66$ & $0.46$ \\
Acceleration peaks/s     & $+0.48$ & $+0.39$ & $+1.48$ & $+0.81$ & $0.46$ \\
Spectral arc length      & $-0.37$ & $+0.04$ & $-1.06$ & $+0.63$ & $0.46$ \\
Mean speed               & $-0.28$ & $-0.01$ & $-0.80$ & $-0.16$ & $0.72$ \\
\bottomrule
\end{tabular}
\end{table}

\subsection{One vocabulary across teachers}
\label{sec:res-dancers}
The signature is shared across the dancers. All three path-geometry descriptors and three dynamic descriptors (i.e., duration, log dimensionless jerk, and acceleration-peak count) move in the predicted direction for all eleven dancers (sign test
$p<0.001$). Acceleration peaks per second and mean speed do so for nine
($p=0.033$), and spectral arc length for eight ($p=0.113$). Duration, jerk and
peak count are also strictly monotone across the three levels for every
dancer. The three amplitude controls move in
the predicted direction for only four to six dancers ($p=0.50$--$0.89$).

\subsection{Machine decodability}
\label{sec:res-decoding}
The commanded hesitancy level can be recovered from the part of the motion that an observer can see
(\Cref{fig:decoding}). \textbf{Supporting H2a}, the Transformer recovers it
well above chance from end-effector linear velocity alone ($\kappa = 0.76
\pm 0.05$, accuracy $0.72$ against $0.33$), and the three velocity channels
lie within one seed-SD of one another ($0.76$, $0.76$, $0.73$ for joint,
end-effector linear and angular velocity), leading us to claim parity rather than
an end-effector advantage. The grouped comparison, which matches
representational richness, is the cleaner test of H2b. The 30-dimensional
end-effector set reaches $\kappa = 0.72 \pm 0.05$ against $0.68 \pm 0.09$
for the 21-dimensional joint set. The ordinal regression shows the same
parity ($\kappa$ of rounded predictions $0.68$ vs.\ $0.69$), and combining
all modalities does not help the Transformer. Under the stronger model, the end-effector set is thus no less decodable than the joint set, \textbf{partially supporting H2b}, because under the LSTM, the joint set is nominally ahead ($\kappa = 0.46 \pm 0.09$ vs.\ $0.52 \pm 0.09$).
Separately, per-dancer accuracy for the end-effector Transformer spans
$0.37$--$0.93$, so aggregate performance conceals substantial variation
across teachers. As a baseline for the decoders, we assign each trajectory to the level whose mean duration, computed from the other ten dancers, is closest to the duration of that trajectory. This duration-only rule reaches $\kappa = 0.75$ (accuracy $0.73$), which is within one seed-SD of the best decoder ($\kappa = 0.76$). The decoders recover no more level information than elapsed time alone provides. Because mean-pooled positional encodings expose sequence length to the Transformer for every feature set, its runs cannot separate duration from the channels themselves, and the gaps among its feature sets (up to $0.14$ in $\kappa$, seed SDs $0.02$--$0.09$) do not rank the representations. Therefore, the ablation shows that decoding saturates, since no feature set meaningfully exceeds the duration-only rule.

\subsection{Human perception}
\label{sec:res-human}
\begin{figure}[t]
  \centering
  \includegraphics[width=0.72\columnwidth, alt={Two panels. Panel a: stacked bars of Phase 1 response codes, with a hesitancy-related share of 0.03 for the direct control, 0.36 for the direct control stretched to 10 seconds, 0.30 for slight, 0.33 for significant, and 0.64 for extreme. Panel b: Phase 2 hesitancy score against stimulus duration, where the hesitant classes score 32, 53, and 76 and lie above the direct controls at 25, 36, and 66.}]{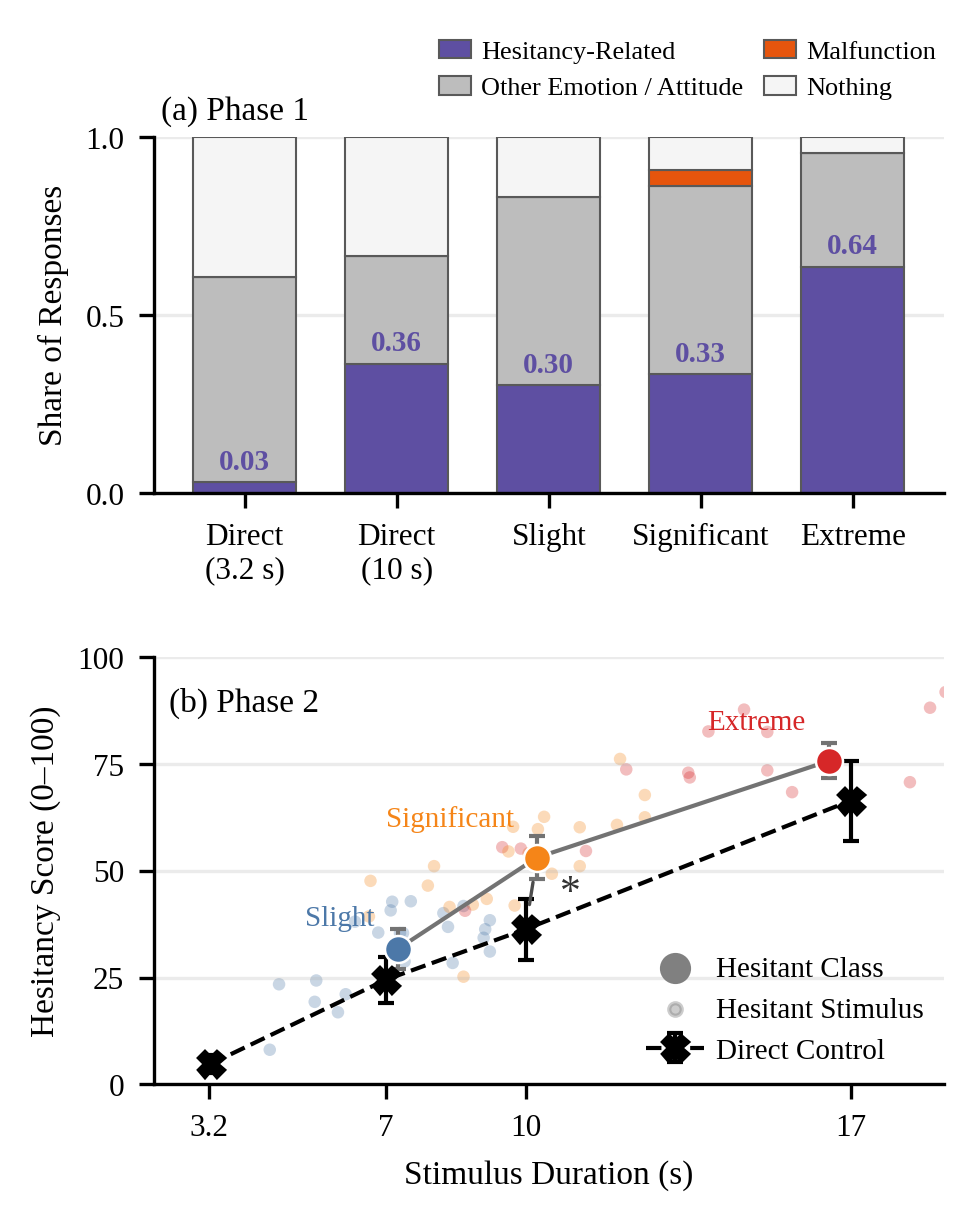}
  \Description{Two panels. Panel a is a stacked bar chart of the Phase 1 response codes for five conditions. The hesitancy-related share is 0.03 for the direct control at 3.2 seconds, 0.36 for the direct control stretched to 10 seconds, 0.30 for the slight level, 0.33 for the significant level, and 0.64 for the extreme level. Panel b plots the Phase 2 hesitancy score against stimulus duration. The hesitant classes score 32, 53, and 76 at about 7, 10, and 17 seconds. The direct controls score 5 at 3.2 seconds and 25, 36, and 66 when stretched to 7, 10, and 17 seconds, below the hesitant class at each matched duration.}
  \caption{Perception study ($n=33$). (a) Phase 1: share of each response code per condition (resolved codes, all 264 responses, coder agreement $\kappa=0.57$). The annotated value is the hesitancy-related share. (b) Phase 2: hesitancy score against stimulus duration. Large markers are condition means with 95\% CIs over participants, for the hesitant classes (circles, solid line) and the direct controls (crosses, dashed line). Faint dots are the 66 per-stimulus means, and the asterisk is the significant duration-matched contrast (Holm $p=0.002$).}
\label{fig:perception}
\end{figure}
33 adults participated in the study (age $M=23.5$, $SD=5.0$, range 18--39, 16 men, 13 women, 2 non-binary, 1 agender, 1 undisclosed) with each session lasting 40--45 minutes. Self-rated robot familiarity was moderate (median 3 of 5), all reported normal or
corrected-to-normal vision, and none had taken part in the authors' previous studies. One second-phase trial (participant 1, trial 15) is
excluded because of a corrupted stimulus file, repaired before all later sessions. In total, 725 of 726 second-phase judgments (593 of 594 on hesitant trajectories) and all 264 first-phase responses remain.

\textbf{Phase 1.} In this phase, the participants described each motion freely, without having been told about hesitancy (\Cref{fig:perception}a). They attributed hesitancy to the natural control in only one of 33 trials. For the hesitant trajectories, the share of hesitancy-related responses rises with the commanded level ($0.30 \rightarrow 0.33 \rightarrow 0.64$). However, the $10$\,s stretched control also draws hesitancy attributions ($0.36$), which shows that merely slowing a motion invites them. Among hesitant trials, attribution rises with level (level entered alone, odds ratio $2.0$ $[1.1, 4.3]$ per step), and this rise is driven by the extreme level (per-participant Wilcoxon, extreme vs.\ slight and vs.\ significant both $p=0.003$, significant vs.\ slight $p=0.70$). Level and duration are too collinear in these 198 binary responses ($r=0.75$) to be separated (entered together, level $0.37$ $[-0.66, 1.48]$ log-odds per step, duration $0.38$ $[-0.46, 1.36]$ per SD). The rise from slight to extreme remains when every coder disagreement is scored against the hypothesis ($0.21 \rightarrow 0.26 \rightarrow 0.50$, Wilcoxon $p=0.005$), and when we exclude the one participant whose responses a coder had previously seen ($\kappa=0.58$, rates within $0.02$).

The remaining responses shift from ``nothing'' toward other attributed states as the level rises (nothing: $0.39$ for the natural control, $0.17 \rightarrow 0.09 \rightarrow 0.05$ across the hesitant levels), and malfunction is almost never read into the motion ($3$ of $264$ responses). At both the slight and the significant level, 35 of 66 responses (53\%) attributed another state. In an exploratory reading of these 70 responses, 40 described the robot as curious about the tower or as inspecting it (e.g., ``curious'', ``examining'', or ``scrutinizing''), while 15 named a confident or assertive state and 6 named deliberation. The participants often referred to sideways excursions, which the path-geometry descriptors measure, and to tilts of the gripper, which they do not. The natural control was mostly read as confident or determined, and the stretched control as gentle, careful, or tired.

\textbf{Phase 2.} Here, the participants knew that the motions express hesitancy, and they rated its level (\Cref{fig:perception}b). Their scores follow the order of the commanded levels ($32 \rightarrow 53 \rightarrow 76$),
the median within-participant Spearman correlation between score and level
is $\rho=+0.73$ (Wilcoxon vs.\ zero, $p<10^{-9}$), and categorical decoding
reaches an accuracy of $0.52$ against a chance level of $0.33$ (quadratic-weighted $\kappa=0.56$). Elapsed time has the largest influence on these judgments. The direct control scores $5$, while its
$7$, $10$ and $17$\,s stretches score $25$, $36$ and $66$, and the duration oracle is more accurate than the pooled participants ($0.76$ vs.\ $0.52$, $31$ of $33$
participants fall below it, $p<10^{-6}$). However, duration does not explain the scores completely. With duration held fixed, level still adds $+13.7$ $[8.8, 18.5]$
and $+20.1$ $[13.1, 27.0]$ points for significant and extreme relative to slight (linear mixed model, duration $+13.1$ $[10.3, 16.0]$ per SD, all
$p<0.001$). The estimates shrink but hold when duration enters on a log scale, which fits the scores better ($+9.3$ $[4.4, 14.1]$ and $+15.4$ $[8.4, 22.4]$, both $p<0.001$), and the cumulative-link model agrees (level $0.83$ $[0.31, 1.39]$
log-odds per step, duration $1.16$ $[0.69, 1.85]$ per SD). At matched durations, the significant class out-scores its $10$\,s control ($53$ vs.\ $36$, Holm $p=0.002$), while the slight
($32$ vs.\ $25$) and extreme ($76$ vs.\ $66$) contrasts run the same way
without reaching significance ($p_{\mathrm{Holm}}=0.16$ each).

H3a is \textbf{supported against the natural control but not against the stretched one}. The participants attribute hesitancy spontaneously, and more often at higher levels. However, slowed direct motion draws these attributions as often as the slight and significant classes do, and only the longer extreme class exceeds it ($0.64$ vs.\ $0.36$, post hoc $p=0.003$). H3b is
\textbf{supported in its first clause but not in its second}, since the participants decode the level well above chance but less accurately than the duration oracle. Phase 1 cannot separate level from duration, whereas Phase 2 can. Among hesitant trajectories, level adds to the score beyond duration, and hesitant motion out-scores direct motion slowed to the same duration (by $+7.9$ to $+12.8$ points, every interval above zero). Thus, perceived hesitancy depends primarily on elapsed time, while the form of the motion contributes to its degree. Which aspect of the form is responsible for this contribution remains open. Across the 66 stimulus means (593 judgments, 11 dancers), neither correction density nor path length predicts the score once level and duration are accounted for ($p>0.6$), and only backtracking fraction does under both duration scalings ($+2.9$ to $+3.6$ points per SD, $p=0.01$--$0.03$, uncorrected, exploratory). Together with the free responses of Phase 1, this result suggests the hypothesis that exploration without retreat is read as information gathering, whereas retreats are read as doubt.
\section{Conclusion and Future Work}
\label{sec:conclusion}

In this work, we investigated how a commanded hesitancy level is expressed in the kinematics of a manipulator's motion, and whether unprimed observers recognize it. We observed that each step up in the level makes the reach longer in time and in distance, less direct, and less fluent, while peak speed and acceleration show no detectable change. A single trajectory from an unseen performer reveals its level, although learned decoders do not exceed a rule based on its duration alone. Unprimed observers attribute hesitancy to these motions spontaneously and rarely to the direct reference trajectory at its original speed. However, their attributions exceed a slowed direct trajectory only at the extreme level. Once the construct is named, they decode the level well above chance, though less accurately than a rule based on elapsed time alone. Finally, they rate hesitant motion higher than direct motion slowed to the same duration. These results add to work suggesting that the timing of a robot's behavior shapes how people perceive it \cite{bo2026fast}.

\textbf{Design implications.} Since the durations, the \SI{0.41}{\metre} reach, and the fixed goal are specific to our task, we offer the following implications as design hypotheses rather than as validated principles. First, the dancers raised the level by adding travel at much the same speed, which may explain why scaling the launch acceleration of the AHP did not change perceived hesitancy \cite{moon2013design}. Second, generators of hesitant motion should be evaluated against a duration-only baseline, since machine decoding saturates on elapsed time, and end-effector signals suffice for this evaluation. Third, merely slowing a motion gives a weaker percept than hesitant motion of the same duration, yet it already draws hesitancy attributions from unprimed observers, which is a hazard for robots that are slow for other reasons. Fourth, the extreme form should be used when hesitancy must be read without priming, since unprimed observers attribute hesitancy reliably only at that level.

\textbf{Limitations.} Four constraints of the teaching study bound these findings. First, the three levels were always performed in the same order, where each level may have been produced in contrast to the previous one or pulled toward it. Neither effect could have created the signature itself, because the slight level already shows every effect in the predicted direction even though it was performed first, with only the direct reference as an anchor. We found no detectable drift between the first and second takes ($+0.3$\,s, $p=0.25$), but we regard the sizes of the gaps between the levels as provisional until a counterbalanced replication. Second, hand-guiding a compliant arm partly sets the pace of the motion, so the near-constant peak speed may reflect the teaching modality. Third, trained dancers may produce a cleaner movement vocabulary than lay demonstrators would. Fourth, our descriptors are defined relative to a point goal on one manipulator and their transfer to other robots and tasks is untested. Moreover, only the attribution phase of the perception study is unprimed, the uniformly stretched controls confound mean speed with elapsed time, and free-form production varies path, speed, and time together, preventing us from isolating the causal contribution of geometry.

\textbf{Future work.} Our next experiment will synthesize stimuli that vary geometry at a fixed duration and speed \cite{tung2026cred}. We also plan to couple the expressed level to a robot's own uncertainty estimate and to measure its effect on trust, intervention, and task performance \cite{hulle2024eyes, ries2025gaze}. The same approach may extend to other functional states that robots communicate through motion.



\begin{acks}
We thank Prof. Alexandra Bacula from Pacific Lutheran University, Prof.\ Madeline Harvey, and her students from Colorado State University for their time, support, and expertise.
\end{acks}

\bibliographystyle{ACM-Reference-Format}
\bibliography{references_final}
\end{document}